%% file: CameraReady2027.tex
\documentclass[letterpaper]{article} 
\usepackage[preprint]{aaai2027}  
\usepackage[hyphens]{url}  
\usepackage{graphicx} 
\usepackage{natbib}  
\usepackage{caption} 
\usepackage{booktabs}
\usepackage{multirow}
\usepackage{amsmath}
\usepackage{amssymb}
\usepackage[table]{xcolor}
\usepackage{array}

\title{Structural Priors Enhance Gait Recognition with Large Vision Models}
\author{
    Shuaijun Jiang\textsuperscript{\rm 1},
    Dingqiang Ye\textsuperscript{\rm 2},
    Zirui Zhou\textsuperscript{\rm 1},
    Dongyang Jin\textsuperscript{\rm 1},
    Chengwei Ye\textsuperscript{\rm 1},
    Chao Fan\textsuperscript{\rm 3},\\
    Vishal M. Patel\textsuperscript{\rm 2},
    Shiqi Yu\textsuperscript{\rm 1,4}\corresponding
}
\affiliations{
    \textsuperscript{\rm 1}Department of Computer Science and Engineering, Southern University of Science and Technology\\
    \textsuperscript{\rm 2}Department of Electrical and Computer Engineering, Johns Hopkins University\\
    \textsuperscript{\rm 3}School of Artificial Intelligence, Shenzhen University\\
      \textsuperscript{\rm 4}Guangdong Provincial Research Center of Trusted Intelligent Computing Engineering Technology, SUSTech \\
    12432671@mail.sustech.edu.cn, dye6@jhu.edu, \{12331257,12332451,12531329\}@mail.sustech.edu.cn,\\
    chaofan996@szu.edu.cn, vpatel36@jhu.edu, yusq@sustech.edu.cn
}

\begin{document}

\maketitle
\pagestyle{plain}
\thispagestyle{plain}

\begin{abstract}
Gait recognition aims to identify individuals by their walking patterns and is particularly valuable in many long-range and low-resolution surveillance scenarios. Existing approaches generally fall into two paradigms. 
The first relies on explicit structural priors such as silhouettes, parsing maps, or skeletons, but requires external preprocessing networks to estimate these modalities, increasing inference complexity and propagating upstream errors.
The second leverages large-scale pretrained vision models to directly learn gait representations from RGB videos; although efficient, these methods often lack gait-specific supervision, leading to appearance-dominated features and limited cross-domain generalization.
To bridge this gap, we propose SupGait, a unified framework that injects structural gait priors into gait feature learning with large vision models. SupGait uses silhouette- and parsing-based supervision to steer representation learning toward gait-relevant structure while preserving appearance cues, yielding a single embedding that captures motion, shape, and semantics. At inference, SupGait requires only RGB inputs, without silhouette or parsing preprocessing.
Extensive evaluations on CCPG, CCGR\_MINI, CASIA-B*, and SUSTech1K demonstrate that SupGait generally outperforms state-of-the-art methods in both in-domain and cross-domain settings, establishing a new benchmark for robust gait recognition in the era of large vision models.
The Code is available at \url{https://github.com/ShiqiYu/OpenGait}.
\end{abstract}


\section{Introduction}
Gait recognition aims to identify individuals from walking patterns observed in video sequences. 
Compared with biometric traits such as 
face~\cite{kim2025sapiensid},
fingerprint,
or iris,
gait can be captured at a distance without active cooperation and remains available under low resolution or partial occlusion. 
These properties make gait particularly suitable for long-range and non-intrusive identification in applications such as intelligent surveillance, access control, identity investigation, and healthcare monitoring~\cite{nixon2006automatic,zhou2024gait,zhou2025pose}, while raising privacy concerns~\cite{ma2024passersby}.

\begin{figure*}[t]
    \centering
    \includegraphics[width=\linewidth]{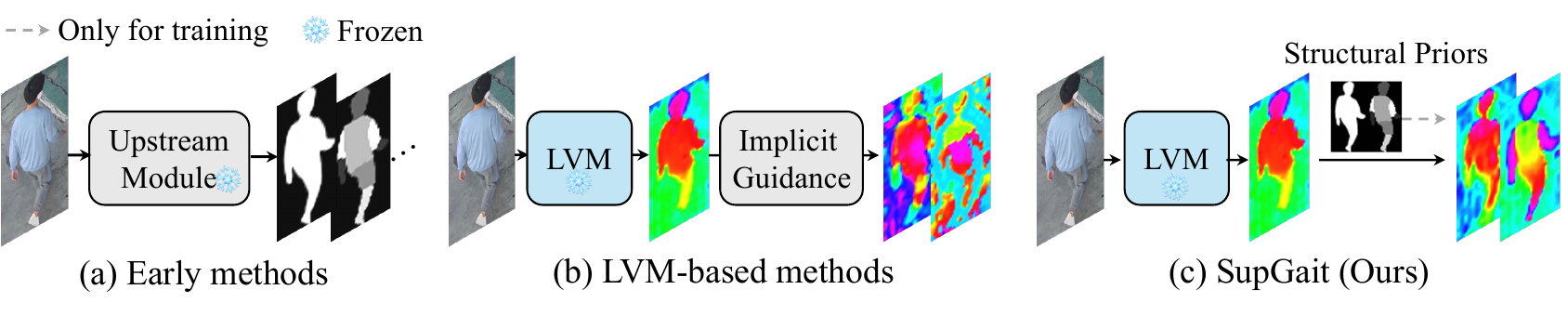}
    \caption{
    Comparison of gait recognition paradigms.
    (a) Early methods rely on external structural estimation networks, introducing extra computation and error propagation.
    (b) LVM-based methods~\cite{ye2024biggait} learn from RGB end-to-end but lack structural supervision.
    (c) SupGait (ours) injects structural supervision into LVM representations during training, producing a unified embedding without external preprocessing at inference.
    }
    \label{fig:intro}
\end{figure*}

Early gait recognition methods~\cite{teepe2021gaitgraph,wang2023dygait,meng2025fastposegait} rely on \emph{explicit structural priors}, such as silhouettes, parsing maps, or skeletons, which are estimated from RGB frames using external preprocessing networks~\cite{he2017mask,li2020self} (Fig.~\ref{fig:intro}(a)). By modeling human structure, these modalities suppress appearance and background interference and improve robustness to challenging covariates, such as occlusion, viewpoint variation, and domain shifts ~\cite{wang2024qagait,gupta2024you,xu2023occlusion,
habib2024watch,ma2023fine}; however, when such estimated modalities are used as inference inputs, the recognition result becomes sensitive to upstream estimation errors, and the extra preprocessing stage reduces inference efficiency~\cite{li2025multi,huang2024occluded}.
By leveraging the strong transferability of large-scale pretrained vision models (LVMs)~\cite{oquab2023dinov2,radford2021learning,kirillov2023segment}, recent studies~\cite{ye2024biggait,ye2025biggergait,denoisinggait} have learned gait representations directly from RGB videos (Fig.~\ref{fig:intro}(b)), yielding significant gains in both efficiency and accuracy. 

However, since LVMs are pretrained on large-scale generic data~\cite{lin2014microsoft}, such as scenes and animals, rather than human-centric data, their pretrained representations provide only limited gait-related priors.
Existing LVM-based gait methods tend to implicitly mine gait-relevant information from these generic representations, rather than explicitly incorporating discriminative gait-specific structural cues.
As a result, the learned representations tend to be appearance-dominated and exhibit limited robustness under severe covariate conditions, such as substantial clothing changes or the presence of carried objects.

Moving beyond the trade-off between structural awareness and pipeline efficiency, we propose \textbf{SupGait}, a unified framework that seamlessly incorporates \textbf{S}tr\textbf{u}ctural \textbf{P}riors into representations extracted from LVMs (Fig.~\ref{fig:intro}(c)). 
Our key insight is to redefine the conventional role of structural priors: rather than treating silhouettes and parsing maps as standalone inputs, SupGait repurposes them as explicit supervisory signals that guide intermediate representations extracted from pretrained backbones toward gait-relevant structures. 
This design retains the rich appearance representations of pretrained LVMs while infusing gait-specific structural awareness, and requires no external preprocessing at inference.

Concretely, the core of SupGait is the Structural Prior Injection (SPI) module, which is pretrained with two complementary components Structural Supervision and Gait Feature Alignment in the first stage of our two-stage training strategy. 
First, \textit{Structural Supervision} attaches prediction heads to intermediate backbone features and trains them to predict silhouette and parsing maps, providing dense, gait-specific supervision that steers the intermediate representations toward structural awareness. 
However, unconstrained structural supervision may cause excessive deviation from the pretrained feature manifold, potentially degrading the LVM's generalizable representations. 
To address this, \textit{Gait Feature Alignment} regularizes the supervised features to remain close to the backbone outputs, thus balancing structural injection with representational preservation. 
Together, these components learn complementary shape and semantic priors for subsequent gait recognition.
Once pretrained, SPI is frozen and used to guide second-stage end-to-end recognition training, without requiring structural preprocessing at inference.

Our contributions are summarized as follows:
\begin{enumerate}
\item We introduce \textbf{SupGait}, a unified framework that incorporates structural gait priors into large vision models as supervisory signals rather than standalone inputs, enabling robust gait representation learning while maintaining RGB-only inference.

\item We design the \textbf{Structural Prior Injection} module, which introduces explicit structural supervision on intermediate representations and aligns the supervised features with pretrained LVM representations to preserve their generalization capability.

\item Extensive experiments on CCPG, CCGR\_MINI, CASIA-B*, and SUSTech1K demonstrate that injecting structural priors into large vision models improves gait recognition, with SupGait achieving state-of-the-art performance in both in-domain and cross-domain settings.
\end{enumerate}

\begin{figure*}[t]
    \centering
    \includegraphics[width=\linewidth]{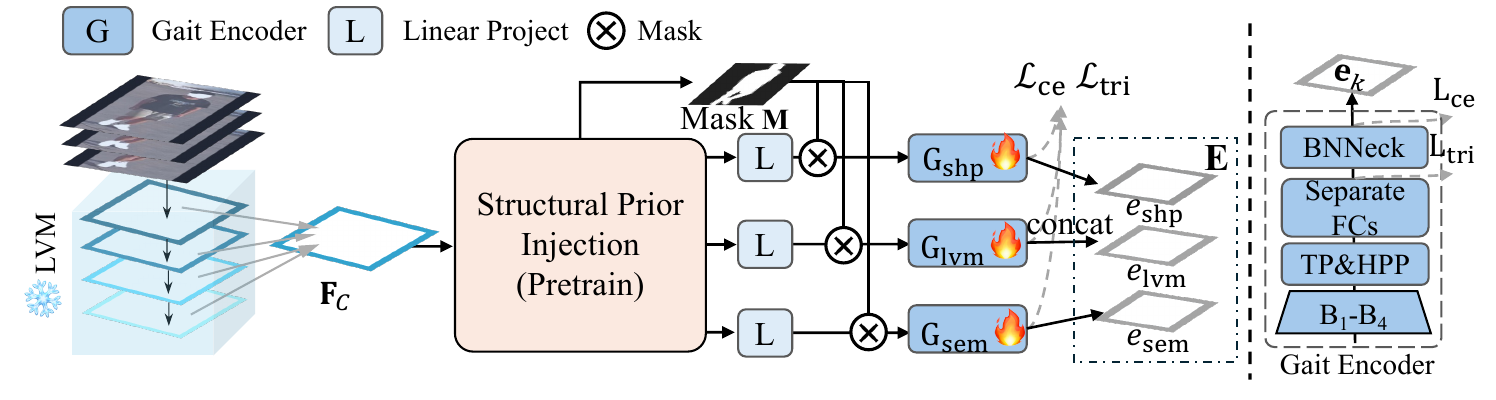}
\caption{
Overall pipeline of SupGait.
The LVM extracts layer-wise features and concatenates them into $\mathbf{F}_c$ (Eq.~\eqref{eq:concat}). 
SupGait follows two stages: The Structural Prior Injection module is first pretrained with structural supervision to learn gait-specific structural priors and the foreground mask $\mathbf{M}$. It is then frozen to guide the subsequent end-to-end gait recognition training.
The resulting branch features are then projected, masked, and processed by three Gait Encoders (Eqs. ~\eqref{eq:linear_proj}–~\eqref{eq:encoder}). Their embeddings are concatenated into E and optimized with $\mathcal{L}_{ce}$ and $\mathcal{L}_{tri}$ (Eq.~\eqref{eq:method_loss}).
}
\label{fig:method}
\end{figure*}

\section{Related Work}

\subsection{Gait Modalities and Methods}

To mitigate background and appearance interference, many gait recognition approaches first extract explicit structural priors via upstream networks (e.g., silhouettes and parsing maps) from RGB sequences and then perform recognition on these structural modalities.
Silhouette-based gait recognition captures body contours and motion patterns, evolving from classical silhouette representations~\cite{han2006individual} to learned set-based, spatial, temporal, and cross-view representations~\cite{Chao2019,fan2022opengait,chai2022lagrange,peng2024glgait,xiong2026gait}.
Recent studies further explore set- and sequence-level modeling to capture long-range gait dynamics~\cite{hou2026gait,hou2026gaitsnippet}.
Beyond silhouettes, structural gait representations include human parsing for part-level semantics~\cite{wang2023gaitparsing,zheng2023parsing,xu2025psgait} and pose- or skeleton-based modeling for explicit body structure~\cite{fu2024cut,guo2025gaitcontour,guo2023physics}.
Other approaches exploit gait periodicity, self-supervised pretraining, and dense 3D representations to enrich structural and temporal cues~\cite{li2022strong,cosma2026model,zheng2022gait3d}.

Beyond single-modality designs, multi-modal approaches integrate appearance and structural cues to enhance gait representations~\cite{peng2024learning,liu2024farsight,zheng2024gaitstr,cui2023multi}.
This paradigm has further been extended beyond RGB sensing to LiDAR, aerial imagery, and event-based data, and heterogeneous sensing modalities~\cite{guo2024camera,han2024gait,li2024aerialgait,xu2026eventgait,lu2026walking,wang2026mmgait}.
However, external structural estimation increases inference complexity and propagates upstream errors to downstream recognition.

To reduce reliance on external structural preprocessing, several methods learn gait representations directly from RGB videos~\cite{song2019gaitnet,li2021end,zhang2020learning}.
Subsequent studies further advance RGB-based gait recognition through diverse representation learning strategies, including synthetic data augmentation, visual prompting, and quality-aware modeling~\cite{dou2022gaitmpl,ma2024learning,hou2022gait,cai2026barbiegait}.
Yet, without explicit structural constraints, gait-irrelevant appearance cues may leak into the learned features~\cite{liang2022gaitedge,denoisinggait}, reducing representation stability under severe cross-condition variation.
Consequently, modality-based pipelines remain competitive in challenging settings and are often used as strong baselines~\cite{fan2022opengait}.

\subsection{Large Vision Models for Gait Representation}

Large vision models (LVMs), typically built on Transformer backbones~\cite{dosovitskiy2020image}, learn transferable representations from large-scale pretraining and support diverse generative tasks~\cite{lan2026flux,xu2026scalar++}.
Recent gait methods adapt pretrained LVMs to RGB sequences and encourage gait-relevant representation learning through feature smoothing~\cite{ye2024biggait}, language guidance~\cite{yang2025bridging,wu2026language}, and geometry-driven denoising~\cite{denoisinggait}. 
Other studies further investigate how gait-relevant information emerges across LVM feature hierarchies and pretraining paradigms~\cite{ye2025biggergait}. 
However, these approaches remain primarily driven by identity-level supervision, without explicitly modeling gait-specific structure, making the representations susceptible to appearance bias and domain shifts.
To address this limitation, we propose SupGait, which bridges these two paradigms by integrating explicit structural gait priors into LVM-based representation learning via internal prior-guided components, enabling end-to-end inference without external preprocessing.

\begin{figure*}[t]
    \centering
    \includegraphics[width=\linewidth]{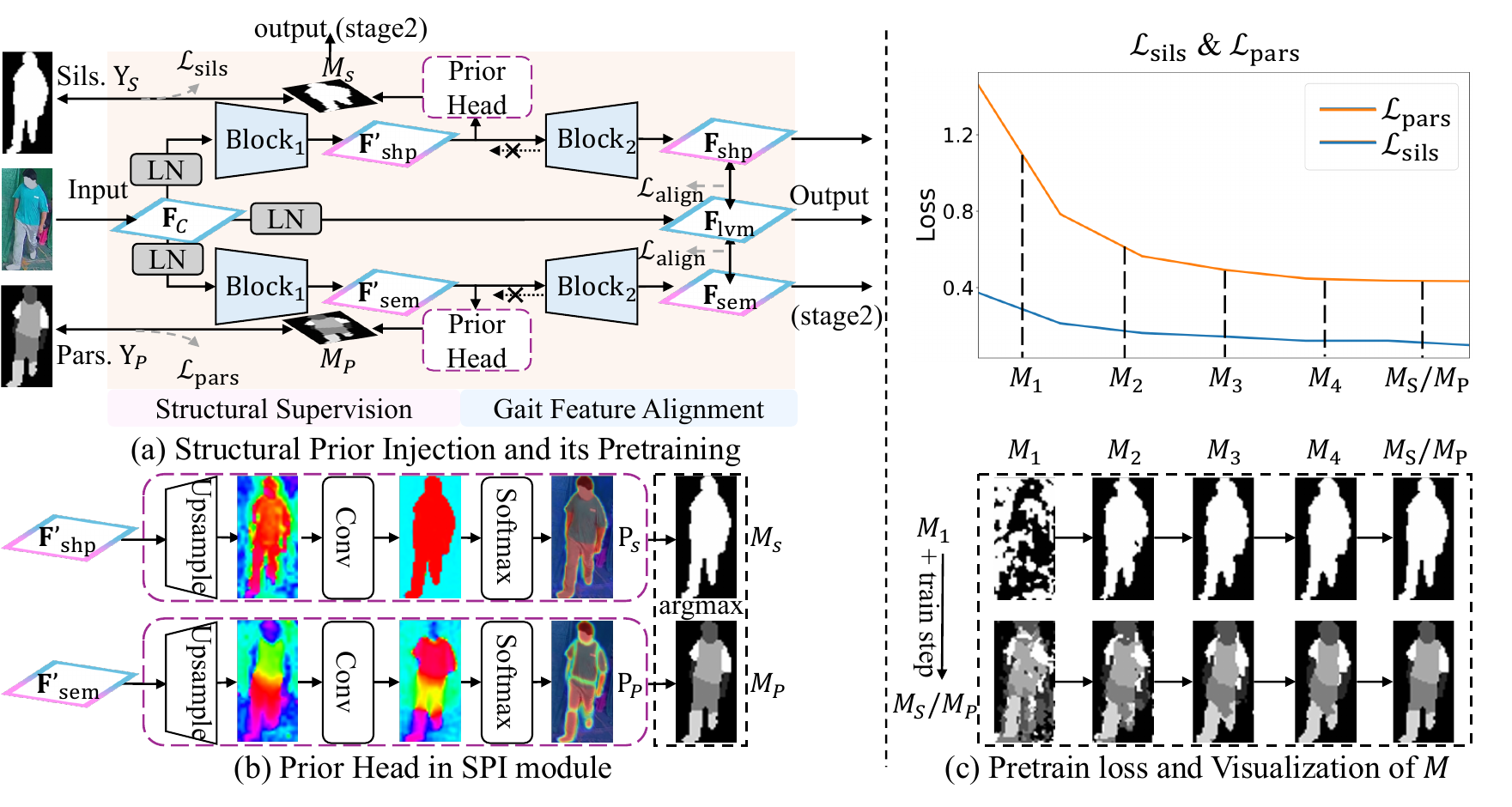}
    \caption{
    Structural Prior Injection module pretraining.
    (a) Overview of the structural prior injection, consisting of \emph{Structural Supervision} and \emph{Gait Feature Alignment}. 
    (b) Architecture of Prior Head.
    (c) Training of mask learning, including pretraining loss curves and visualization of predicted masks across training steps.
    }
    \label{fig:stage1_pretrain}
\end{figure*}

\section{SupGait}

\subsection{Overview}

As illustrated in Fig.~\ref{fig:method}, SupGait incorporates structural priors into intermediate LVM representations through Structural Prior Injection (SPI).
Inspired by Gait-D~\cite{zhang2019gait}, SupGait leverages auxiliary supervision during pretraining, but explicitly injects gait-specific structure into pretrained LVM representations.
SPI comprises \textit{Structural Supervision} (StS) and \textit{Gait Feature Alignment} (GFA), and is pretrained and then frozen to guide end-to-end gait recognition training.

Given an RGB sequence $\mathbf{V}_r$, the pretrained LVM extracts multi-level features from different Transformer layers. 
Inspired by HSTL~\cite{wang2023hierarchical}, which hierarchically models gait features at different spatial granularities, and BiggerGait~\cite{ye2025biggergait}, which aggregates representations across LVM layers, we sample non-adjacent layers at fixed intervals and group them to construct a compact multi-level representation:
\begin{equation}
\mathbf{F}_c = \mathcal{E}(\mathbf{V}_r),
\label{eq:concat}
\end{equation}
where $\mathcal{E}(\cdot)$ denotes the pretrained LVM together with the layer-grouping operation. 
By combining non-adjacent layers, this design captures rich and complementary information across hierarchical feature levels.

The concatenated representation $\mathbf{F}_c$ is then processed by SPI module to produce branch-wise features:
\begin{equation}
\mathbf{F}_{k} = \mathcal{J}_{k}(\mathbf{F}_c),
\quad k \in \{\mathrm{shp}, \mathrm{sem}\},
\label{eq:proj}
\end{equation}
where $\mathcal{J}_{k}(\cdot)$ denotes the corresponding SPI branch. 
Meanwhile, the appearance feature $\mathbf{F}_{\mathrm{lvm}}$ is derived from $\mathbf{F}_{\mathrm{c}}$. 

Following prior works~\cite{ye2024biggait,ye2025biggergait}, we use the same GaitBase-style gait encoders G for fair recognition. 
The features $\{\mathbf{F}_{\mathrm{lvm}},\mathbf{F}_{\mathrm{shp}},\mathbf{F}_{\mathrm{sem}}\}$
are projected to a compact dimension, then masked by the foreground mask $\mathbf{M}$ from SPI module and fed into branch-wise gait encoders G:
\begin{equation}
\mathbf{f}_{k}
= \mathcal{L}\big(\mathbf{F}_{k}\big) \odot \mathbf{M},
\quad k \in \{\mathrm{lvm}, \mathrm{shp}, \mathrm{sem}\},
\label{eq:linear_proj}
\end{equation}
\begin{equation}
\mathbf{E} = \{\mathbf{e}_{k} = \mathrm{G}_{k}(\mathbf{f}_{k})\},
\quad k \in \{\mathrm{lvm}, \mathrm{shp}, \mathrm{sem}\}.
\label{eq:encoder}
\end{equation}

where $\mathcal{L}(\cdot)$ denotes the branch-wise projection and $\mathrm{G}_{k}(\cdot)$ denotes the corresponding gait encoder.

Training follows a two-stage strategy.
We first pretrain the SPI module using $\mathcal{L}_{\mathrm{pretrain}}$. The pretrained SPI is then frozen, and the recognition network is optimized end-to-end using triplet and cross-entropy losses:
\begin{equation}
\mathcal{L}_{\mathrm{rec}}
=
\lambda_{\mathrm{tri}}\mathcal{L}_{\mathrm{tri}}
+
\lambda_{\mathrm{ce}}\mathcal{L}_{\mathrm{ce}},
\quad
\lambda_{\mathrm{tri}}=\lambda_{\mathrm{ce}}=1.0.
\label{eq:method_loss}
\end{equation}
Structural priors are used only as training supervision. During inference, SupGait takes only RGB sequences as input.

\subsection{Structural Prior Injection}

As illustrated in Fig.~\ref{fig:stage1_pretrain}(a), the goal of structural prior injection is to impose structure supervision on intermediate LVM representations during training while preserving a pure RGB inference pipeline. 
Instead of introducing structural modalities as additional inputs, SupGait integrates structural constraints directly into the representation learning process.
The module consists of two components: \textit{Structural Supervision} (StS), which learns dense structural priors from intermediate features, and \textit{Gait Feature Alignment} (GFA), which regularizes structure-enhanced representations to remain consistent with the original LVM feature space.

\subsubsection{Structural Supervision}

To learn structural priors from intermediate representations, we introduce the Prior Head (PH) module that predicts dense silhouette and human parsing maps, as illustrated in Fig.~\ref{fig:stage1_pretrain}(b).
These predictions provide spatial supervision that encourages the intermediate features extracted from the backbone to focus on human regions and structural layouts.

Specifically, intermediate backbone features are first projected to class-aware representations using a lightweight projection block $\text{Block}_{1}$, producing $\mathbf{F}'_{\mathrm{shp}}$ and $\mathbf{F}'_{\mathrm{sem}}$. 
$\text{Block}_{1}$ consists of two $1\times1$ convolution layers with BatchNorm and GELU activations, which first reduce the channel dimension and then project features to class-aware responses corresponding to the structural priors.
Prior Head first upsamples these features using bilinear interpolation to match the resolution of the supervision masks, and then predicts pixel-wise logits. 
The logits are normalized with a softmax layer to obtain probability maps $\mathbf{P}$.

The predictions are supervised using a pixel-wise cross-entropy loss $\mathcal{L}_{sts}$:
\begin{align}
\mathcal{L}_{sts} 
= - \sum_{u} \sum_{c} Y(u,c)\log P(u,c),
\end{align}
where $Y(u,c)$ denotes the label of class $c$ at spatial location $u$, and $P(u,c)$ represents the predicted probability for class $c$ at location $u$.

Two prediction heads are used to produce silhouette and parsing priors, yielding probability maps $\mathbf{P}_s$ and $\mathbf{P}_p$. 
Discrete masks are obtained by
\begin{align}
\mathbf{M}_k = \arg\max \mathbf{P}_k ,
\quad k \in \{\mathrm{s}, \mathrm{p}\}.
\label{eq:mask}
\end{align}

Through dense foreground and part-level supervision, PH encourages intermediate representations to capture human-centric structural cues instead of appearance textures that may vary across clothing or environments.

\begin{table*}[t]
\centering
{\small
\setlength{\tabcolsep}{1.2pt}
\begin{tabular}{cccccccccccccccc}
\toprule
\multirow[c]{3}{*}{{\begin{tabular}[c]
{c}Training\\Dataset\end{tabular}}} &
\multirow[c]{3}{*}{Input} &
\multirow[c]{3}{*}{Method} &
\multirow[c]{3}{*}{Venue} &
\multicolumn{11}{c}{Testing Dataset} &
\multirow[c]{3}{*}{Avg} \\
\cmidrule(lr){5-15}
& & & &
\multicolumn{4}{c}{CCPG} &
\multicolumn{2}{c}{CCGR*} &
\multicolumn{2}{c}{SUSTech1K} &
\multicolumn{3}{c}{CASIA-B*} \\
\cmidrule(lr){5-8} \cmidrule(lr){9-10} \cmidrule(lr){11-12} \cmidrule(lr){13-15}
& & & &
CL & UP & DN & BG &
R-1 & R-5 &
CL & R-1 &
NM & BG & CL \\
\midrule

\multirow{16}{*}{CCPG} 
& Silh. & GaitPart~\cite{fan2020gaitpart} & CVPR’20 &
64.3 & 67.8 & 68.6 & 71.7 &
2.4 & 6.9 & 8.1 & 13.5 & 51.2 & 41.9 & 26.0 & 30.9\\
& Silh. & GaitGL~\cite{gaitgl} & ICCV’21 &
68.3 & 76.2 & 67.0 & 76.7 &
3.3 & 8.4 & 25.4 & 33.6 & 63.1 & 58.5 & 46.3 & 41.2\\
& Silh. & GaitBase~\cite{fan2022opengait} & CVPR'23 &
71.6 & 75.0 & 76.8 & 78.6 &
2.8 & 7.3 & 9.5 & 16.8 & 59.1 & 52.7 & 30.4 & 35.6\\
& Silh. & DeepGaitV2~\cite{deepgaitv2} & TPAMI'25 &
78.6 & 84.8 & 80.7 & 89.2 &
3.7 & 9.1 & 27.0 & 38.4 & 74.6 & 67.2 & 50.2 & 47.4\\
& Silh. & FoundationGait~\cite{ye2026silhouette} & ECCV'26 &
80.1 & 86.0 & 83.8 & 90.8 &
8.5 & 17.9 & 29.7 & 36.5 & 67.3 & 59.4 & 42.6 & 46.7\\
& Silh. & CoD$^2$~\cite{xiong2026gait} & AAAI'26 &
80.1 & 86.9 & 81.6 & 90.9 &
- & - &
- & - &
- & - & - & -\\
& Silh.+Skel. & BiFusion~\cite{peng2024learning} & MTA’24 &
62.6 & 67.6 & 66.3 & 66.0 &
- & - & - & - & - & - & - & -\\
& Silh.+Pars. & XGait~\cite{zheng2024takes} & MM'24 &
72.8 & 77.0 & 79.1 & 80.5 &
- & - & - & - & - & - & - & -\\
& \shortstack{Silh.+Pars.+Flow} & MultiGait++~\cite{jin2024exploring} & AAAI’25 &
83.9 & 89.0 & 86.0 & 91.5 &
- & - & - & - & - & - & - & -\\
& RGB+Silh. & DenoisingGait~\cite{denoisinggait} & CVPR'25 &
84.0 & 88.0 & 90.1 & 95.9 &
- & - & 37.3 & 59.1 & 83.9 & 76.1 & 34.8 & -\\
& RGB & Gait-X~\cite{gaitx} & ICCV'25 &
82.0 & 86.0 & 90.7 & 95.7 &
- & - & 47.9 & 73.4 & 81.8 & 76.9 & 28.5 & -\\
& RGB & BigGait~\cite{ye2024biggait} & CVPR'24 &
82.6 & 85.9 & 87.1 & 93.1 &
7.4 & 16.3 & 43.7 & 56.4 & 77.4 & 71.5 & 33.6 & 53.0\\
& RGB & BiggerGait*~\cite{ye2025biggergait} & NeurIPS'25 &
89.0 & 91.9 & 94.0 & 97.2 &
14.5 & 25.3 & \textbf{69.5} & 80.4 & 91.6 & 87.7 & 54.7 & 66.5\\
& RGB & LMGait~\cite{wu2026language} & AAAI'26 &
84.8 & 87.0 & 88.5 & 93.6 &
- & - &
45.6 & 59.3 &
81.6 & 75.4 & 35.4 & -\\
& RGB & GaitMax~\cite{huang2026unlocking} & CVPR’26 &
86.6 & 88.2 & 90.2 & 93.2 &
- & - & 55.0 & 59.7 & 85.6 & 86.9 & 46.2 & -\\
& RGB & SupGait & Ours &
\textbf{91.9} & \textbf{93.8} & \textbf{94.6} & \textbf{97.4} &
\textbf{14.8} & \textbf{25.7} & 68.0 & \textbf{82.2} & \textbf{95.6} & \textbf{93.1} & \textbf{63.8} & \textbf{68.9}\\

\midrule[1pt]

\multirow{5}{*}{CCGR*} &
Silh. & GaitBase & CVPR'23 &
20.8 & 31.3 & \textbf{38.3} & 70.2 &
21.1 & 37.8 &
28.7 & 48.0 & 66.3 & 57.7 & 33.9 & 40.5\\
& Silh. & DeepGaitV2 & TPAMI'25 &
23.0 & 37.1 & 36.5 & 69.9 &
26.4 & 45.2 &
32.1 & 51.7 & 72.0 & 62.0 & 36.6 & 44.1\\
& RGB & BigGait & CVPR'24 &
22.9 & 42.2 & 25.0 & 80.5 &
88.0 & 95.9 &
71.9 & 85.6 & 90.1 & 87.9 & 58.4 & 73.7\\
& RGB & BiggerGait* & NeurIPS'25 &
22.6 & 44.9 & 31.5 & 85.8 &
87.8 & 95.8 &
83.7 & 93.8 & 96.9 & \textbf{96.3} & 65.6 & 78.5\\
& RGB & SupGait & Ours &
\textbf{30.6} & \textbf{55.7} & 33.7 & \textbf{93.5} &
\textbf{89.1} & \textbf{95.9} &
\textbf{87.9} & \textbf{96.6} & \textbf{99.1} & 95.7 & \textbf{71.0} & \textbf{81.9}\\

\bottomrule
\end{tabular}
}
\caption{
Performance comparison across methods and datasets CCPG, CCGR*, SUSTech1K, CASIA-B*.
CCGR* indicates CCGR\_MINI dataset.
BiggerGait* refers to the grouping-based BiggerGait.
Results on the training dataset correspond to within-domain evaluation, while results on the remaining datasets correspond to cross-domain evaluation. Avg denotes the mean Rank-1 accuracy across the four datasets.}
\label{tab:performance}
\end{table*}

\subsubsection{Gait Feature Alignment}

Although structural supervision encourages the model to focus on human regions, it does not guarantee compatibility with the original LVM feature space. 
This compatibility is important because gait datasets are much smaller than the data used to pretrain LVMs. 
Directly optimizing structure-aware branches may cause feature drift and overfitting, leading to misalignment with the appearance representation used for recognition.

To address this issue, we introduce a structure-enhanced feature alignment constraint. 
As illustrated in Fig.~\ref{fig:stage1_pretrain}(a), the structure-aware features predicted by the structural supervision branch are processed by a projection block (Block$_2$), which shares the same architecture as the projection block used in the structural supervision stage (Block$_1$). 
This block maps the structure-aware features back to the original LVM feature dimension, producing reconstructed features $\mathbf{F}_{\mathrm{shp}}$ and $\mathbf{F}_{\mathrm{sem}}$.
We then align these features with the appearance representation $\mathbf{F}_{\mathrm{lvm}}$ using an $\ell_1$ consistency loss:
\begin{equation}
\mathcal{L}_{\mathrm{align}} =
\|\mathbf{F}_{\mathrm{shp}} - \mathbf{F}_{\mathrm{lvm}}\|_{1} 
+ 
\|\mathbf{F}_{\mathrm{sem}} - \mathbf{F}_{\mathrm{lvm}}\|_{1}.
\end{equation}

To prevent the alignment objective from altering the original backbone representation, gradients from $\mathcal{L}_{\mathrm{align}}$ are not propagated to the LVM branch (indicated by the stop-gradient operator in Fig.~\ref{fig:stage1_pretrain}(a)). 
This design preserves the pretrained feature distribution while encouraging the structure-aware branches to adapt toward the LVM representation space.

The overall pretraining objective is defined as
\begin{equation}
\mathcal{L}_{\mathrm{pretrain}}
=
\mathcal{L}_{sts} + \mathcal{L}_{\mathrm{align}}
=
\mathcal{L}_{\mathrm{sils}}
+
\mathcal{L}_{\mathrm{pars}}
+
\mathcal{L}_{\mathrm{align}}.
\label{eq:loss_pre}
\end{equation}

As shown in Fig.~\ref{fig:stage1_pretrain}(c), both silhouette and parsing supervision losses decrease and converge during pretraining, indicating stable learning of structural priors.

\section{Experiments}

\subsection{Datasets}

We evaluate SupGait on four RGB-based gait recognition benchmarks: CCPG~\cite{li2023depth}, CCGR\_MINI~\cite{Zou2024CCGR}, SUSTech1K~\cite{shen2023lidargait}, and CASIA-B*~\cite{yu2006framework}.
CCPG serves as our primary benchmark, on which we report Rank-1 accuracy under CL, UP, DN, and BG conditions, excluding identical-view cases.
CCGR provides broader viewpoint and covariate coverage.
Following BigGait~\cite{ye2024biggait} and BiggerGait~\cite{ye2025biggergait}, we adopt the official mini version CCGR\_MINI and report Rank-1 and Rank-5 accuracy.
SUSTech1K and CASIA-B* serve as additional cross-domain benchmarks, with Rank-1 accuracy reported under the CL condition and across all conditions for SUSTech1K, and under NM, BG, and CL conditions for CASIA-B*.
We follow the official dataset splits and evaluation protocols for all benchmarks.

\subsection{Implementation Details}

We implement SupGait in OpenGait framework~\cite{fan2022opengait}, 
using DINOv2-S~\cite{oquab2023dinov2} as the backbone LVM and resize all input frames to $448\times224$ accordingly. 
The SPI module is pretrained on the training split of CCPG, with silhouettes and parsing maps generated by U-Net~\cite{ronneberger2015u} and QANet~\cite{yang2022quality}, respectively. The pretrained SPI is then frozen and reused across datasets.
We use SGD with momentum $0.9$, weight decay $5\times10^{-4}$, and an initial learning rate of $0.1$.
Training runs for 30k iterations on CCPG with learning rate decay at 15k and 25k, and 70k iterations on CCGR\_MINI with decay at 25k, 45k, 60k, and 65k.
Each mini-batch contains 8 identities, 4 sequences per identity, and 30 frames per sequence.
We follow OpenGait's sampling protocol with sequence-consistent horizontal flipping as the sole augmentation.
Experiments use eight NVIDIA Quadro RTX 6000 GPUs and two Intel Xeon Gold 6132 CPUs with Ubuntu 24.04, Python 3.8.20, PyTorch 2.4.1, CUDA 11.8, and cuDNN 9.1.
Unless otherwise specified, we follow OpenGait's deterministic setting, where each distributed process uses its rank as the random seed (0--7).

\subsection{Main Results}

We train SupGait on CCPG and CCGR\_MINI and evaluate both within-domain and cross-domain performance on four benchmarks, comparing with representative silhouette approaches, multimodal approaches, and RGB-based methods.

\subsubsection{Cross-domain Evaluation}
The cross-domain results in Tab.~\ref{tab:performance} demonstrate stable generalization across datasets. 
When trained on CCPG, SupGait generally improves performance on all target datasets, including +0.3\% Rank-1 on CCGR\_MINI, +1.8\% Rank-1 on SUSTech1K, and up to +9.1\% on CASIA-B* under the CL setting. 
When trained on CCGR\_MINI, SupGait also maintains strong transfer ability, improving CCPG by +8.0\% on CL, +10.8\% on UP, +2.2\% on DN, and +7.7\% on BG, while achieving +4.2\% on CL on SUSTech1K and overall improvements on CASIA-B*. 
These results indicate stable cross-dataset performance under different training sources.

Cross-domain evaluation further shows that transfer performance depends on the covariate distribution of the source and target datasets. 
When trained on CCGR\_MINI, RGB-based models transfer well to SUSTech1K and CASIA-B*, where appearance-related cues such as pants, shoes, or visible faces may remain relatively stable and thus can be exploited as appearance shortcuts. 
CCPG differs from these datasets: its clothing-change protocol includes upper-body, lower-body, and full-body clothing variations, making appearance shortcuts less reliable. 
This discrepancy is also reflected in the cross-domain results, where transfer performance varies substantially across dataset pairs with different covariate distributions.
Nevertheless, SupGait achieves overall performance gains across these settings, suggesting that structural-prior supervision mitigates this data-bias issue and improves robustness to covariate shifts.

\subsubsection{Within-domain Evaluation}

As shown in Tab.~\ref{tab:performance}, SupGait achieves the best within-domain performance on both CCPG and CCGR\_MINI. Notably, these improvements are obtained under RGB-only inference, without relying on external upstream models at inference time.

On CCPG, SupGait obtains Rank-1 accuracies of 91.9\%, 93.8\%, 94.6\%, and 97.4\% on CL, UP, DN, and BG, respectively, with an average of 94.4\%. Compared with the strongest baseline, BiggerGait*, SupGait improves CL and UP by +2.9\% and +1.9\%, respectively.
On CCGR\_MINI, SupGait achieves 89.1\% Rank-1 and 95.9\% Rank-5 accuracy, outperforming BigGait by 1.1\% and BiggerGait* by 1.3\% in Rank-1. These results suggest that structural prior supervision helps LVM features capture more structure-aware gait representations, improving robustness under diverse and challenging covariate conditions.

\begin{table*}[t]
\centering

\setlength{\tabcolsep}{1.2pt}
\begin{tabular}{cclcccccccccccc}
\toprule
Training
& Input
& Method
& \multicolumn{4}{c}{CCPG}
& \multicolumn{2}{c}{CCGR*}
& \multicolumn{2}{c}{SUSTech1K}
& \multicolumn{3}{c}{CASIA-B*}
& Avg \\
\cmidrule(lr){4-7}
\cmidrule(lr){8-9}
\cmidrule(lr){10-11}
\cmidrule(lr){12-14}
Dataset
&
&
& CL & UP & DN & BG
& R-1 & R-5
& CL & R-1
& NM & BG & CL
& \\
\midrule

\multirow{6}{*}{CCPG}

& RGB
& BigGait~\cite{ye2024biggait}
& 82.6 & 85.9 & 87.1 & 93.1
& 7.4 & 16.3
& 43.7 & 56.4
& 77.4 & 71.5 & 33.6
& 53.0 \\

& RGB
& BiggerGait*~\cite{ye2025biggergait}
& 89.0 & 91.9 & 94.0 & 97.2
& 14.5 & 25.3
& \textbf{69.5} & 80.4
& 91.6 & 87.7 & 54.7
& 66.5 \\

& \shortstack{RGB+Silh.+Pars.}
& SupGait$_{R+S+P}$
& 91.5 & 94.0 & \textbf{95.0} & \textbf{97.6}
& 12.0 & 21.9
& 61.9 & 76.8
& 87.3 & 83.9 & 52.0
& 64.4 \\

& RGB
& SupGait$_{\text{w/o Pretrain}}$
& 80.2 & 85.5 & 89.6 & 95.1
& 6.7 & 13.9
& 61.7 & 76.6
& 72.4 & 65.7 & 26.7
& 56.5 \\

& RGB
& SupGait$_{\text{w/o GFA}}$
& 91.1 & \textbf{94.0} & 94.6 & 97.3
& 13.1 & 23.8
& 65.7 & 77.8
& 94.6 & 91.7 & 62.7
& 67.1 \\

& RGB
& SupGait(Ours)
& \textbf{91.9} & 93.8 & 94.6 & 97.4
& \textbf{14.8} & \textbf{25.7}
& 68.0 & \textbf{82.2}
& \textbf{95.6} & \textbf{93.1} & \textbf{63.8}
& \textbf{68.9} \\

\bottomrule
\end{tabular}

\caption{
Ablation studies of Structural Prior Injection (SPI) on
CCPG, CCGR*, SUSTech1K, and CASIA-B*.
CCGR* indicates CCGR\_MINI dataset.
BiggerGait* refers to the grouping-based BiggerGait.
SupGait$_{R+S+P}$ denotes the variant without SPI,
which directly uses RGB, silhouettes, and parsing maps as recognition inputs.
SupGait$_{\text{w/o Pretrain}}$ denotes the variant without structural prior pretraining, and
SupGait$_{\text{w/o GFA}}$ denotes the variant without Gait Feature Alignment.
}
\label{tab:spi_ablation}
\end{table*}

\subsection{Visualization of Activation Maps}

\begin{figure}[t]
\centering
\includegraphics[width=\linewidth]{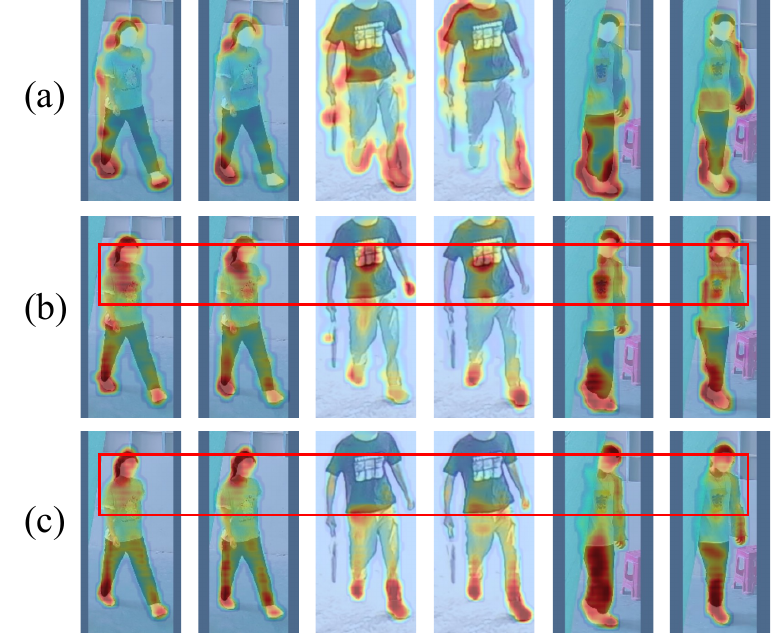}
\caption{Activation Maps of different LVM-based gait methods.
(a) BigGait mainly attends to the human body contours.
(b) BiggerGait attends to human regions but places more emphasis on gait-irrelevant appearance cues, such as clothing textures. Red boxes highlight representative clothing-pattern regions.
(c) SupGait (ours) concentrates on human-centric regions while suppressing these gait-irrelevant responses.
}
\label{fig:heatmap}
\end{figure}

Fig.~\ref{fig:heatmap} compares the Activation Maps of BigGait, BiggerGait, and SupGait.
For visualization, we use the third-layer gait encoder feature for BigGait and the mean third-layer feature across all gait encoders for BiggerGait and SupGait.
BigGait primarily attends to the human silhouette, resulting in relatively limited performance.
BiggerGait focuses more on human regions and performs better, but remains sensitive to gait-irrelevant appearance cues such as clothing patterns.
SupGait further suppresses these gait-irrelevant responses and concentrates on human-centric regions.
This suggests that structural supervision encourages the model to rely less on dataset-specific appearance cues and more on gait-relevant structural information, contributing to more robust generalization across different domains and covariate conditions, consistent with the results in Tab.\ref{tab:performance}.

\subsection{Ablation Study}
\subsubsection{Ablation on Structural Prior Contributions}

Tab.~\ref{tab:ablation} evaluates the complementary contributions of the LVM representation, shape prior, and semantic prior on CCPG.

\begin{table}[t]
\centering

\setlength{\tabcolsep}{1mm}
\begin{tabular}{c|ccc|cccc}
\toprule
\multirow{2}{*}{\shortstack{Idx}}
& \multirow{2}{*}{\shortstack{LVM \\ $\mathbf{e}_{lvm}$}}
& \multirow{2}{*}{\shortstack{Shape \\ $\mathbf{e}_{shp}$}}
& \multirow{2}{*}{\shortstack{Semantics \\ $\mathbf{e}_{sem}$}}
& \multicolumn{4}{c}{CCPG} \\
\cmidrule(lr){5-8}
& & & & CL & UP & DN & BG \\
\midrule
(a) &  &  & \checkmark  & 84.9 & 88.2 & 89.9 & 95.4 \\
(b) &  & \checkmark &  & 83.9 & 87.9 & 89.8 & 95.0 \\
(c) & \checkmark &  &  & 85.9 & 88.5 & 91.0 & 96.0 \\
(d) &  & \checkmark & \checkmark & 87.7 & 91.0 & 92.2 & 96.5 \\
(e) & \checkmark & \checkmark &  & 90.7 & 92.6 & 94.1 & 97.4 \\
(f) & \checkmark &  & \checkmark & 91.4 & 93.6 & 94.5 & 97.1 \\
(g) & \checkmark & \checkmark & \checkmark & \textbf{91.9} & \textbf{93.8} & \textbf{94.6} & \textbf{97.4} \\
\bottomrule
\end{tabular}

\caption{Ablation on structural prior guidance on CCPG.
LVM: generic LVM representation;
Shape: shape structure prior;
Semantics: semantics structure prior.}
\label{tab:ablation}
\end{table}

Among the single-prior settings (a)–(c), the performance differences are small, suggesting that the proposed Gait Feature Alignment preserves LVM representations while incorporating structural guidance.
As shown in Tab.~\ref{tab:ablation}, introducing structural priors improves over the baseline LVM representation (c).
When combined with the LVM feature ((e) and (f)), both priors lead to further gains.
Using both priors together (g) achieves the best performance, especially on the challenging CL and UP subsets.
These results indicate that the shape prior captures coarse human structure, while the semantics prior provides complementary part-level cues.
Their combination leads to more robust gait representations.

\subsubsection{Ablation on Structural Prior Injection}

Tab.~\ref{tab:spi_ablation} evaluates the effectiveness of SPI and its key components.
Directly using RGB, silhouettes, and parsing maps as recognition inputs (SupGait$_{R+S+P}$) generally performs worse than SupGait, especially across domains, supporting structural priors as supervision rather than additional inference inputs. 
Without structural pretraining (SupGait$_{\text{w/o Pretrain}}$), SupGait retains the recognition architecture but fails to explicitly learn structural priors, causing substantial degradation. 
This indicates that the gains cannot be explained merely by additional branches or model capacity, but rely on structure-aware representations learned from silhouette and parsing supervision. 
Removing GFA (SupGait$_{\text{w/o GFA}}$) also degrades cross-domain performance, confirming its role in preserving the generalization of pretrained LVM features during structural prior injection.

\subsection{Computational Complexity Analysis}

Tab.~\ref{tab:complexity} compares the computational cost and performance of LVM-based gait methods on CCPG.
Incorporating SPI strategy into BigGait substantially improves recognition performance while requiring fewer computations than BiggerGait* (22.9 vs. 29.8 GFLOPs), demonstrating the effectiveness of structural prior injection beyond simply scaling computation.
With comparable computation to the not grouping-based BiggerGait (45.2 vs. 45.7 GFLOPs), SupGait achieves higher accuracy on CL, UP, and DN using only about half the parameters (72.0M vs. 142.2M).
SupGait also consistently outperforms the BiggerGait* across all conditions. These results demonstrate that the performance gains of SupGait primarily arise from effective structural prior injection rather than merely increased model capacity.

\begin{table}[t]
\centering

\setlength{\tabcolsep}{1mm}
\begin{tabular}{c|cc|cccc}
\toprule
\multirow{2}{*}{Method}
& \multirow{2}{*}{Params}
& \multirow{2}{*}{GFLOPs}
& \multicolumn{4}{c}{CCPG} \\
\cmidrule(lr){4-7}
& & & CL & UP & DN & BG \\
\midrule
BigGait     & 30.8M  & 14.5 & 82.6 & 85.9 & 87.1 & 93.1 \\
BigGait-SPI & 54.8M  & 22.9 & 88.3 & 90.6 & 93.3 & 96.7 \\
BiggerGait* & 43.6M  & 29.8 & 89.0 & 91.9 & 94.0 & 97.2 \\
BiggerGait  & 142.2M & 45.7 & 89.8 & 92.1 & 93.7 & \textbf{97.5} \\
SupGait(Ours)     & 72.0M  & 45.2 & \textbf{91.9} & \textbf{93.8} & \textbf{94.6} & 97.4 \\
\bottomrule
\end{tabular}

\caption{Computational complexity and performance comparison of LVM-based gait methods on CCPG.
BiggerGait*~\cite{ye2025biggergait} refers to the grouping-based BiggerGait.
BigGait-SPI denotes BigGait~\cite{ye2024biggait} enhanced with the proposed SPI strategy.
}
\label{tab:complexity}
\end{table}

\section{Conclusion and Future Work}
\noindent\textbf{Conclusion}
In this work, we investigate how structural priors can enhance gait recognition with large vision models.
We propose SupGait, which injects silhouette-based shape and parsing-based semantic supervision into pretrained LVM representations to promote discriminative gait-relevant structural features.
By preserving pretrained representation quality while introducing explicit structural guidance, SupGait improves robustness and cross-domain generalization while retaining RGB-only end-to-end inference.
Our results demonstrate the effectiveness of integrating structural priors into LVM-based gait recognition.

\noindent \textbf{Future Work}
(i) Although SupGait performs well across multiple benchmarks, its gait priors mainly come from body shape and semantic parsing. In future work, we may introduce modalities with richer dynamic information, such as optical flow, depth, and 3D meshes, to improve robustness under occlusion and large view changes.
(ii) We will also study larger LVMs with different pretraining paradigms and analyze how model scale and objectives affect structural cues to inform prior injection and branch fusion.

\clearpage
\bibliography{aaai2027}

\clearpage
\appendix

\setcounter{figure}{0}
\setcounter{table}{0}
\setcounter{equation}{0}

\renewcommand{\thefigure}{A\arabic{figure}}
\renewcommand{\thetable}{A\arabic{table}}
\renewcommand{\theequation}{A\arabic{equation}}

\input{appendix}

\end{document}

%% file: appendix.tex
\raggedbottom
\twocolumn[
    \begin{center}
        {\LARGE\bfseries Appendix\par}
        \vspace{0.7em}
    \end{center}
    \noindent
This appendix describes how SupGait learns structural priors and reports additional experiments on the model's generalization and robustness.
Section~\ref{app:implementation} details the SPI pretraining schedule, the choice of loss weights, and the grouping of Transformer layers.
Section~\ref{app:generalization} compares alternative structural priors, LVM pretraining paradigms, and backbone sizes.
Section~\ref{app:robustness} examines the impact of perturbing structural pretraining labels and degrading RGB inputs on recognition.
Section~\ref{app:visualization} compares predicted masks with their annotations and visualizes intermediate features from the shape and semantic branches.\par
]

\section{SPI Pretraining and Layer Grouping}
\label{app:implementation}

\subsection{SPI Pretraining Protocol}

The SPI module is pretrained on the training split of CCPG, with silhouettes and parsing maps generated by U-Net~\cite{ronneberger2015u} and QANet~\cite{yang2022quality}, respectively.
We pretrain the Structural Prior Injection (SPI) module for 10,000 iterations before gait recognition training. The optimizer is SGD with an initial learning rate of 0.1, momentum of 0.9, and weight decay of $5\times10^{-4}$. 
We use MultiStepLR with a decay factor of 0.1 and milestones at 4,000 and 8,000 iterations. The resulting learning rate is 0.1 for the first 4,000 iterations, 0.01 for the next 4,000, and 0.001 for the final 2,000. The same deterministic setting as in the main experiments is used unless otherwise specified. 
After pretraining, SPI is frozen and used to guide the second-stage recognition training.

\subsection{Loss Weights}

We further investigate the effect of different loss weights in SPI pretraining.
The pretraining objective is formulated as
\begin{equation}
\mathcal{L}_{\mathrm{pretrain}}
=
\lambda_{\mathrm{sils}}\mathcal{L}_{\mathrm{sils}}
+
\lambda_{\mathrm{pars}}\mathcal{L}_{\mathrm{pars}}
+
\lambda_{\mathrm{align}}\mathcal{L}_{\mathrm{align}}.
\end{equation}

By default, all three loss weights are set to 1.0.
We independently reduce each weight to 0.5 while keeping the other two unchanged. We pretrain three SPI models, one for each modified loss weight configuration, and then evaluate each pretrained SPI variant within the original model.

As shown in Tab.~\ref{tab:loss_weights}, reducing any of the three loss weights leads to performance degradation across all four datasets.
Halving the alignment weight produces the largest drop on CASIA-B*, where Rank-1 accuracy falls from 84.2\% to 79.4\%. On SUSTech1K, halving the parsing weight has the largest effect, reducing accuracy from 82.2\% to 77.5\%.
Equal weighting achieves the best performance across all four datasets, suggesting that all three loss terms contribute to effective SPI pretraining.
Therefore, we set all three weights to 1.0 in our default configuration.

\begin{center}
\begin{minipage}{\linewidth}
\captionsetup{type=table}
\centering
\small
\renewcommand{\arraystretch}{1.15}
\caption{
Effect of different loss weights in SPI pretraining.
Each loss weight is independently reduced to 0.5 while the remaining weights are fixed at 1.0.
All results are reported as Rank-1 accuracy (\%).
}
\label{tab:loss_weights}

\setlength{\tabcolsep}{2pt}
\resizebox{\linewidth}{!}{
\begin{tabular}{ccc|cccc}
\toprule
\multicolumn{3}{c|}{Loss Weights} &
\multicolumn{4}{c}{Rank-1 Accuracy (\%)} \\
\cmidrule(lr){1-3}
\cmidrule(lr){4-7}
$\lambda_{\mathrm{sils}}$ &
$\lambda_{\mathrm{pars}}$ &
$\lambda_{\mathrm{align}}$ &
CCPG & CCGR\_MINI & CASIA-B* & SUSTech1K \\
\midrule
\rowcolor{gray!15}
1.0 & 1.0 & 1.0
& \textbf{94.4} & \textbf{14.8}
& \textbf{84.2} & \textbf{82.2} \\
0.5 & 1.0 & 1.0
& 92.0 & 11.4 & 79.7 & 77.9 \\
1.0 & 0.5 & 1.0
& 92.2 & 11.7 & 80.7 & 77.5 \\
1.0 & 1.0 & 0.5
& 91.9 & 11.5 & 79.4 & 77.9 \\
\bottomrule
\end{tabular}
}
\end{minipage}
\end{center}

\subsection{Layer Grouping and Mask Aggregation}

Following the layer grouping paradigm in BiggerGait~\cite{ye2025biggergait}, we group intermediate LVM features according to their Transformer layer indices.
The grouping is performed along the encoder-depth dimension rather than the spatial or temporal dimensions of gait features.

\begin{figure*}[!t]
    \centering
    \includegraphics[width=\linewidth]{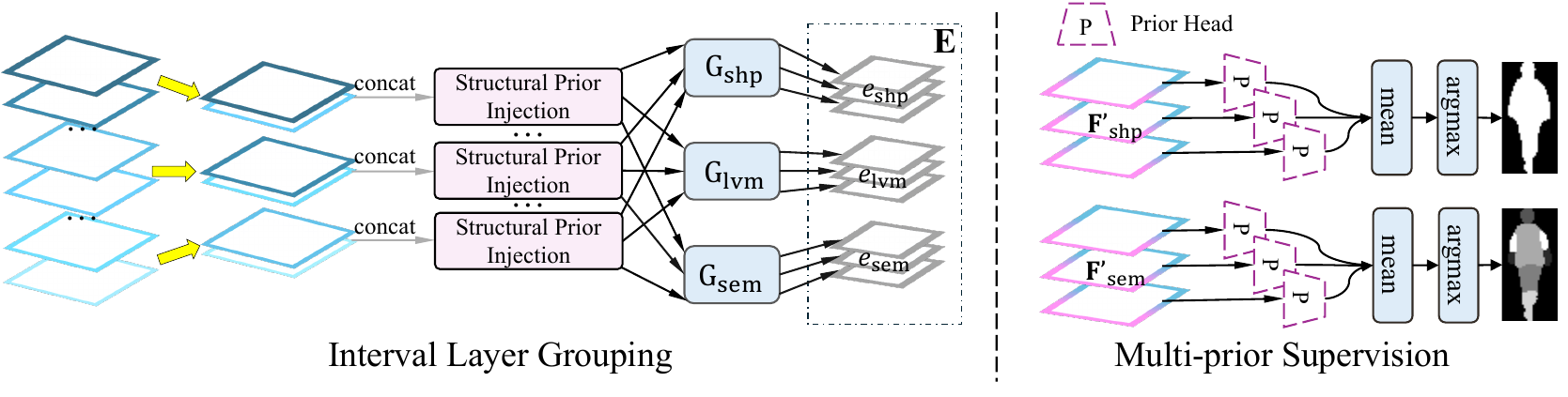}
    \caption{
    \textbf{Layer organization and structural mask generation in SupGait.}
    Left: intermediate LVM features are organized into groups according to their Transformer-layer indices.
    Right: an independent Prior Head is assigned to each group, and the predicted probability maps are averaged to obtain the final structural masks.
    The grouping is performed along the encoder-depth dimension rather than the spatial or temporal dimensions.
    }
    \label{fig:layer}
\end{figure*}

As illustrated in Fig.~\ref{fig:layer}, for the 12-layer DINOv2-S backbone, we adopt interval sampling to divide the Transformer layers into three groups:
\begin{equation}
\begin{aligned}
\mathcal{G}_1 &= \{1,4,7,10\},\\
\mathcal{G}_2 &= \{2,5,8,11\},\\
\mathcal{G}_3 &= \{3,6,9,12\}.
\end{aligned}
\end{equation}
The intermediate features within each group are concatenated and processed independently for structural prior injection and gait feature extraction.
Each group draws features from four different depths, and each of the 12 layers contributes to exactly one group.

An independent Prior Head is assigned to each group, and the predicted probability maps from all groups are averaged before generating the final structural masks.

\subsection{Effect of Layer Grouping}

We compare two layer configurations in SupGait.
SupGait$_{12f}$ directly concatenates features from all 12 Transformer layers, while SupGait organizes the intermediate features into three groups as described above.
All other training and evaluation settings remain unchanged.

As shown in Tab.~\ref{tab:ilg_ablation}, the two configurations achieve average accuracies of 66.0\% and 68.9\%, respectively.
The gains range from 0.7 percentage points on CCPG to 5.2 points on CASIA-B*. On SUSTech1K, grouping raises accuracy from 77.8\% to 82.2\%.
Based on these results, we adopt the three-group configuration as the default setting in SupGait.

\begin{center}
\begin{minipage}{\linewidth}
\captionsetup{type=table}
\centering
\small
\renewcommand{\arraystretch}{1.12}
\caption{
Comparison of different layer configurations under CCPG training.
SupGait$_{12f}$ directly concatenates features from all 12 Transformer layers, while SupGait organizes the intermediate features into three groups.
All results are reported as Rank-1 accuracy (\%).
Avg denotes the mean Rank-1 accuracy across the four datasets.
CCGR* denotes CCGR\_MINI.
}
\label{tab:ilg_ablation}

\setlength{\tabcolsep}{2pt}
\resizebox{\linewidth}{!}{
\begin{tabular}{c|ccccc}
\toprule
\multirow{2}{*}{Method} &
\multicolumn{5}{c}{Rank-1 Accuracy (\%)} \\
\cmidrule(lr){2-6}
& CCPG & CCGR* & CASIA-B* & SUSTech1K & Avg \\
\midrule
SupGait$_{12f}$
& 93.7 & 13.3 & 79.0 & 77.8 & 66.0 \\
\rowcolor{gray!15}
SupGait
& \textbf{94.4} & \textbf{14.8}
& \textbf{84.2} & \textbf{82.2}
& \textbf{68.9} \\
\bottomrule
\end{tabular}
}
\end{minipage}
\end{center}

\section{Structural Priors and LVM Backbones}
\label{app:generalization}

\subsection{Alternative Structural Priors}

In the main experiments, SupGait adopts silhouettes and parsing maps as structural priors, given their widespread use in gait recognition.
To investigate the applicability of SPI to other gait priors, we further evaluate skeleton maps and optical flow as alternative supervisory signals during pretraining.
Each variant uses the corresponding prior during SPI pretraining. All four variants take only RGB frames as input at inference.

As shown in Tab.~\ref{tab:prior_generalization}, all four priors improve recognition performance over the RGB baseline.
Skeleton maps achieve performance comparable to silhouettes and parsing maps, while optical flow achieves the highest accuracy under the CL, UP, and DN conditions, possibly because it explicitly captures motion dynamics relevant to gait recognition.

Under CL, optical flow improves Rank-1 accuracy from 85.9\% to 92.0\%, yielding a gain of 6.1 points. Under BG, silhouettes outperform optical flow by 0.3 points. Skeleton and parsing supervision differ by 0.5 percentage points under both CL and UP, by 0.3 points under DN, and by just 0.1 points under BG.
These results suggest that SPI is not limited to silhouette and parsing supervision and can accommodate different types of gait priors.

\begin{center}
\begin{minipage}{\linewidth}
\captionsetup{type=table}
\centering
\small
\renewcommand{\arraystretch}{1.12}
\caption{
Performance of SupGait with different gait priors on CCPG.
Each prior is introduced as a supervisory signal during SPI pretraining, while inference relies solely on RGB inputs.
}
\label{tab:prior_generalization}

\setlength{\tabcolsep}{2pt}
\begin{tabular*}{\linewidth}{@{\extracolsep{\fill}}l|cccc@{}}
\toprule
\multirow{2}{*}{Configuration} &
\multicolumn{4}{c}{CCPG Rank-1 Accuracy (\%)} \\
\cmidrule(lr){2-5}
& CL & UP & DN & BG \\
\midrule
RGB Baseline
& 85.9 & 88.5 & 91.0 & 96.0 \\
\midrule
RGB+Silhouette
& 90.7 & 92.6 & 94.1 & \textbf{97.4} \\
RGB+Parsing
& 91.4 & 93.6 & 94.5 & 97.1 \\
RGB+Skeleton
& 91.9 & 94.1 & 94.8 & 97.2 \\
RGB+Flow
& \textbf{92.0} & \textbf{94.3} & \textbf{95.3} & 97.1 \\
\bottomrule
\end{tabular*}
\end{minipage}
\end{center}

\subsection{Different LVM Pretraining Paradigms}

We evaluate SupGait with SAM-S~\cite{kirillov2023segment}, CLIP-S~\cite{radford2021learning}, and DINOv2-S~\cite{oquab2023dinov2} to examine its dependence on the pretrained LVM backbone. The corresponding input resolutions are $512\times256$, $224\times224$, and $448\times224$, respectively. Other training and evaluation settings remain unchanged.

Tab.~\ref{tab:lvm_performance} compares SupGait with BiggerGait* under the same backbone. SupGait improves the overall average accuracy from 59.0\% to 64.3\% with SAM-S and from 64.0\% to 65.4\% with CLIP-S. 
With DINOv2-S, SupGait achieves the best overall result of 68.9\%, compared with 66.5\% for BiggerGait*. These results show that the gains of structural prior injection are consistently robust across LVMs with different pretraining paradigms.

SAM-S yields the largest average gain of 5.3 percentage points.
With CLIP-S, SupGait outperforms BiggerGait* by 11.6 and 5.3 percentage points under the CL condition on CASIA-B* and CCPG, respectively.

DINOv2-S yields the strongest performance and is used as the default backbone in the main experiments.

\begin{table*}[!t]
\centering
\small
\renewcommand{\arraystretch}{1.12}
\caption{
Performance comparison of BiggerGait*~\cite{ye2025biggergait}
and SupGait trained on CCPG~\cite{li2023depth} with different
large vision model backbones.
The last column reports the average Rank-1 accuracy over four datasets.
CCGR* denotes CCGR\_MINI, and BiggerGait* denotes the grouping-based
BiggerGait.
}
\label{tab:lvm_performance}
\resizebox{\textwidth}{!}{
\begin{tabular}{ccccccccccccccccc}
\toprule
\multirow{3}{*}{
\begin{tabular}[c]{@{}c@{}}
Training\\
Dataset
\end{tabular}}
&
\multirow{3}{*}{Input}
&
\multirow{3}{*}{Method}
&
\multirow{3}{*}{LVM}
&
\multirow{3}{*}{Venue}
&
\multicolumn{12}{c}{Testing Dataset}
\\
\cmidrule{6-17}
& & & & &
\multicolumn{4}{c}{CCPG}
&
\multicolumn{2}{c}{CCGR*}
&
\multicolumn{2}{c}{SUSTech1K}
&
\multicolumn{3}{c}{CASIA-B*}
&
\multirow{2}{*}{Avg}
\\
\cmidrule(lr){6-9}
\cmidrule(lr){10-11}
\cmidrule(lr){12-13}
\cmidrule(lr){14-16}
& & & & &
CL & UP & DN & BG &
R-1 & R-5 &
CL & R-1 &
NM & BG & CL &
\\
\midrule

\multirow{6}{*}{CCPG}
& RGB
& BiggerGait*
& SAM-S
& NeurIPS'25
& 86.9 & 89.4 & 92.3 & 95.8
& 9.1 & 17.2 & 60.8 & 74.4 & 79.7 & 74.9 & 28.9 & 59.0
\\

& RGB
& SupGait
& SAM-S
& Ours
& 90.6 & 93.5 & 94.0 & 97.0
& 10.8 & 19.4 & 64.0 & 79.1 & 92.2 & 88.3 & 39.5 & 64.3
\\

& RGB
& BiggerGait*
& CLIP-S
& NeurIPS'25
& 78.9 & 83.8 & 87.9 & 96.1
& 13.9 & 24.2 & 63.1 & 81.5 & 92.3 & 87.1 & 42.9 & 64.0
\\

& RGB
& SupGait
& CLIP-S
& Ours
& 84.2 & 87.9 & 90.2 & 96.6
& 13.4 & 23.4 & 59.1 & 78.8 & 93.3 & 90.7 & 54.5 & 65.4
\\

& RGB
& BiggerGait*
& DINOv2-S
& NeurIPS'25
& 89.0 & 91.9 & 94.0 & 97.2
& 14.5 & 25.3 & \textbf{69.5} & 80.4 & 91.6 & 87.7 & 54.7 & 66.5
\\

& RGB
& SupGait
& DINOv2-S
& Ours
& \textbf{91.9}
& \textbf{93.8}
& \textbf{94.6}
& \textbf{97.4}
& \textbf{14.8} & \textbf{25.7} & 68.0 & \textbf{82.2}
& \textbf{95.6} & \textbf{93.1} & \textbf{63.8}
& \textbf{68.9}
\\

\bottomrule
\end{tabular}
}
\end{table*}

\subsection{Scaling the LVM Backbone}

We further investigate whether SupGait benefits from scaling the LVM backbone.
Specifically, we replace DINOv2-S (small) with DINOv2-L (large) while keeping the rest of the framework unchanged.
As shown in Table~\ref{tab:larger_lvm}, increasing the backbone capacity substantially improves recognition performance.
DINOv2-S achieves 91.9/93.8/94.6/97.4 on CCPG under the CL/UP/DN/BG conditions, while DINOv2-L improves these results to 94.1/94.6/96.7/97.9, respectively.
Scaling yields the largest gains under CL and DN, at 2.2 and 2.1 percentage points, respectively.
The consistent gains suggest that a larger LVM backbone provides richer and more discriminative visual representations, which can be effectively exploited by SupGait for gait recognition.
The gains come with increased model complexity: the parameter count rises from 72.0M to 605.2M and computation from 45.2 to 339.0 GFLOPs (Tab.~\ref{tab:larger_lvm}).

\begin{center}
\begin{minipage}{\linewidth}
\captionsetup{type=table}
\centering
\small
\renewcommand{\arraystretch}{1.12}
\caption{
Performance of SupGait with different DINOv2 backbone scales on CCPG.
Para. and GFLOPs denote the number of parameters and computational cost, respectively.
}
\label{tab:larger_lvm}

\resizebox{\linewidth}{!}{
\begin{tabular}{c|cc|cccc}
\toprule
\multirow{2}{*}{Backbone} &
\multicolumn{2}{c|}{Model Complexity} &
\multicolumn{4}{c}{CCPG} \\
\cmidrule(lr){2-3}
\cmidrule(lr){4-7}
& Para. & GFLOPs & CL & UP & DN & BG \\
\midrule
DINOv2-S
& 72.0M & 45.2
& 91.9 & 93.8 & 94.6 & 97.4 \\

DINOv2-L
& 605.2M & 339.0
& \textbf{94.1} & \textbf{94.6} & \textbf{96.7} & \textbf{97.9} \\
\bottomrule
\end{tabular}
}
\end{minipage}
\end{center}

\section{Robustness to Degraded Labels and Inputs}
\label{app:robustness}

\subsection{Perturbing Structural Labels}

To investigate the sensitivity of SupGait to the quality of structural supervision, we conduct experiments on CCPG by perturbing the silhouette and parsing maps used for SPI pretraining.
We apply morphological erosion along the boundaries of the structural labels, while dilation is applied to the entire silhouette and each semantic class of the parsing maps independently, both using a $3\times3$ kernel.
Since masks learned from dilated labels may introduce environmental information and artificially inflate recognition accuracy, we use masks obtained without dilation in the dilation experiment.
We also apply random erasing with a probability of 0.5 and an erasing area ranging from 5\% to 20\% of the input area.
All other training and evaluation settings remain unchanged.

As shown in Tab.~\ref{tab:label_quality}, erosion leads to the largest performance degradation across all four conditions, reducing accuracy by 5.1 percentage points under CL but only 0.2 under BG.
In contrast, dilation and random erasing have relatively minor effects on recognition performance, with accuracy variations within 0.4 percentage points across all conditions.
Random erasing even slightly improves recognition accuracy under UP and DN.

These results suggest that SupGait is more sensitive to the systematic loss of structural information along body boundaries than to the expansion of semantic regions or the random removal of local regions.
The particularly pronounced degradation under CL further highlights the importance of fine-grained structural information for gait recognition under clothing changes.
Overall, SupGait exhibits robustness to certain forms of imperfect structural supervision, although its sensitivity varies with the type of perturbation.

\begin{center}
\begin{minipage}{\linewidth}
\captionsetup{type=table}
\centering
\small
\renewcommand{\arraystretch}{1.12}
\caption{
Recognition performance of SupGait under different structural label perturbations during SPI pretraining.
Results are reported as Rank-1 accuracy on CCPG.
}
\label{tab:label_quality}

\setlength{\tabcolsep}{2pt}
\begin{tabular*}{\linewidth}{@{\extracolsep{\fill}}l|cccc@{}}
\toprule
\multirow{2}{*}{Structural Labels} &
\multicolumn{4}{c}{CCPG Rank-1 Accuracy (\%)} \\
\cmidrule(lr){2-5}
& CL & UP & DN & BG \\
\midrule
Original
& \textbf{91.9} & 93.8 & 94.6 & \textbf{97.4} \\
\midrule
Eroded
& 86.8 & 90.8 & 92.9 & 97.2 \\
Dilated
& 91.7 & 93.9 & 94.6 & 97.4 \\
Erased
& 91.5 & \textbf{94.1} & \textbf{94.9} & 97.3 \\
\bottomrule
\end{tabular*}
\end{minipage}
\end{center}

\subsection{Recognition with Low-Resolution Inputs}

We further evaluate SupGait's robustness under challenging low-resolution inputs.
We use Real-ESRGAN~\cite{wang2021real} to generate low-resolution RGB inputs that simulate low-quality surveillance conditions, applying $2\times$ downsampling with a probability of 30\% and $4\times$ downsampling with a probability of 30\%.

As shown in Table~\ref{tab:low_resolution}, all methods suffer substantial performance degradation under low-resolution inputs.
Nevertheless, SupGait consistently achieves considerably higher accuracy than both BigGait and BiggerGait across all conditions.
SupGait improves over BiggerGait by 13.6--16.5 percentage points across the four conditions.

These results demonstrate that structural prior injection substantially improves the robustness of RGB-based gait representations against severe resolution degradation and image corruption in low-quality surveillance scenarios.

\begin{center}
\begin{minipage}{\linewidth}
\captionsetup{type=table}
\centering
\small
\renewcommand{\arraystretch}{1.12}
\caption{
Performance comparison under simulated low-resolution conditions.
Recognition performance is reported as Rank-1 accuracy on CCPG.
}
\label{tab:low_resolution}

\begin{tabular*}{\linewidth}{@{\extracolsep{\fill}}ccccc@{}}
\toprule
\multirow{2}{*}{Method} &
\multicolumn{4}{c}{CCPG} \\
\cmidrule(lr){2-5}
& CL & UP & DN & BG \\
\midrule
BigGait~\cite{ye2024biggait}
& 52.4 & 44.9 & 48.0 & 55.4 \\
BiggerGait~\cite{ye2025biggergait}
& 54.4 & 47.8 & 52.4 & 57.8 \\
SupGait (Ours)
& \textbf{68.0} & \textbf{62.9} & \textbf{68.4} & \textbf{74.3} \\
\bottomrule
\end{tabular*}
\end{minipage}
\end{center}

\clearpage
\onecolumn

\section{Visual Analysis of Structural Priors}
\label{app:visualization}

\subsection{Predicted Silhouette and Parsing Masks}

To further qualitatively assess the masks generated by the Prior Head, we visualize the predicted silhouette and parsing masks in
Fig.~\ref{fig:vis_mask}.
Given raw RGB frames, the Prior Head produces silhouette masks $M_s$ and parsing masks $M_p$ that are visually consistent with their corresponding structural annotations $Y_s$ and $Y_p$.
As shown in Fig.~\ref{fig:vis_mask}, the predicted masks consistently retain human body structures while suppressing gait-irrelevant regions. In particular, the carried bags highlighted by the red boxes in the RGB inputs are largely excluded from both the silhouette and parsing predictions. This observation shows that the learned structural priors focus on human body structure rather than gait-irrelevant factors.

\begin{center}
\begin{minipage}{\linewidth}
\captionsetup{type=figure}
    \centering
    \includegraphics[width=0.80\textwidth]{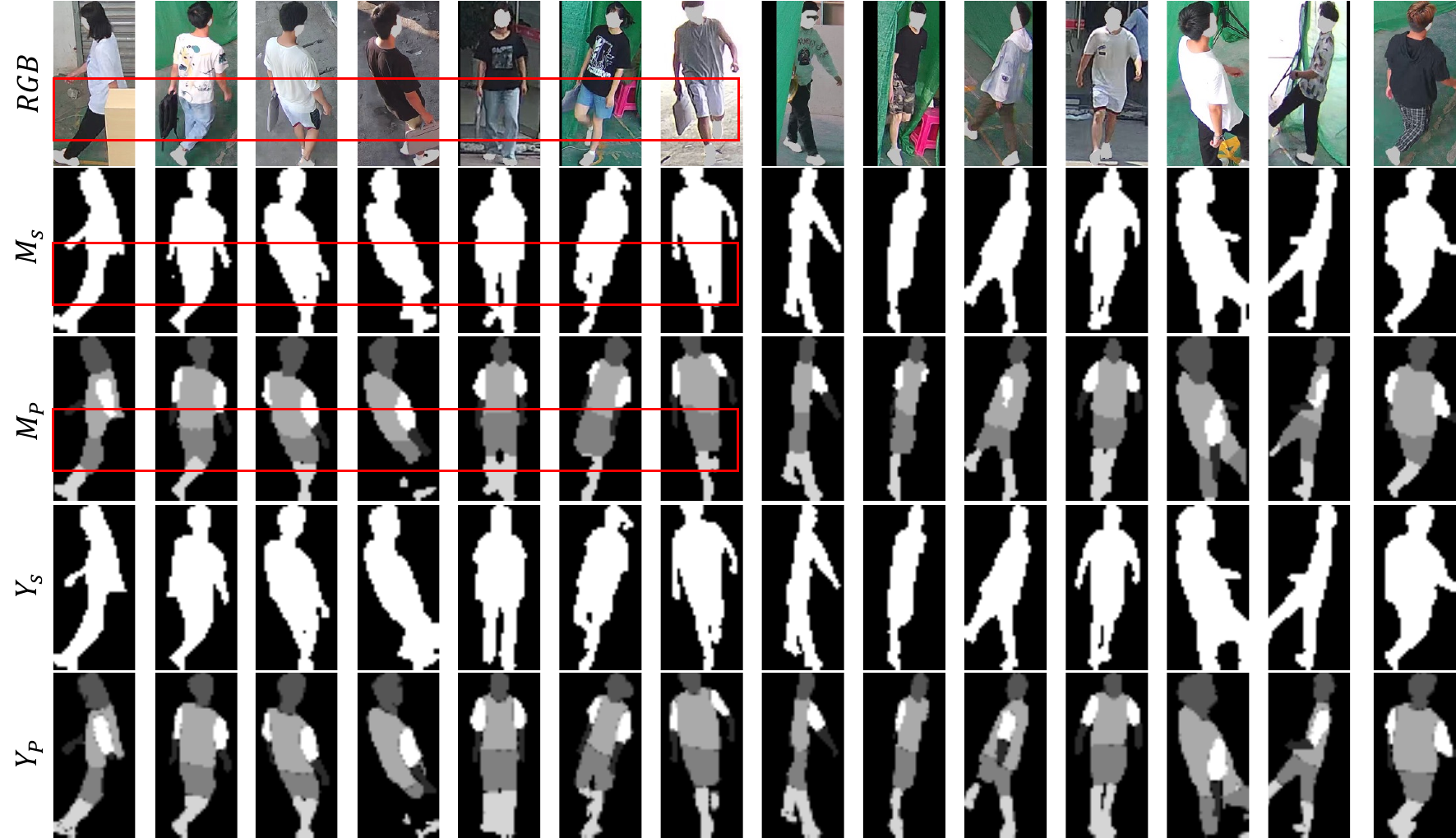}
    \caption{
    \textbf{Visualization of structural masks predicted by the Prior Head.}
    RGB denotes the input RGB frames.
    $M_s$ and $M_p$ denote the predicted silhouette and parsing masks, respectively, while $Y_s$ and $Y_p$ denote their corresponding structural annotations.
    The highlighted regions show that the predicted masks closely preserve body contours and major semantic parts, while effectively suppressing background clutter and other gait-irrelevant factors.
    }
    \label{fig:vis_mask}
\end{minipage}
\end{center}

\clearpage
\subsection{Intermediate Prior Features}

Figure~\ref{fig:vis_prior_more} visualizes intermediate representations from the two structural branches. 
The shape branch $F'_{\mathrm{shp}}$ primarily responds to body contours and global structures, with continuous activations around the foreground silhouette. In contrast, the semantic branch $F'_{\mathrm{sem}}$ exhibits localized responses over different body regions, reflecting sensitivity to part-level structures.
After projection through the Prior Head, both branches become structure-oriented while retaining distinct characteristics: the shape branch emphasizes global body geometry, whereas the semantic branch preserves fine-grained part-aware responses. 

These observations indicate that the two branches capture complementary structural information, with shape supervision providing global geometric constraints and semantic supervision contributing part-level guidance. Together, they enable complementary structural prior injection into LVM representations, consistent with the quantitative gains from combining both priors reported in Tab.~\ref{tab:ablation}.

\begin{center}
\begin{minipage}{\linewidth}
\captionsetup{type=figure}
    \centering
    \includegraphics[width=0.95\textwidth]
    {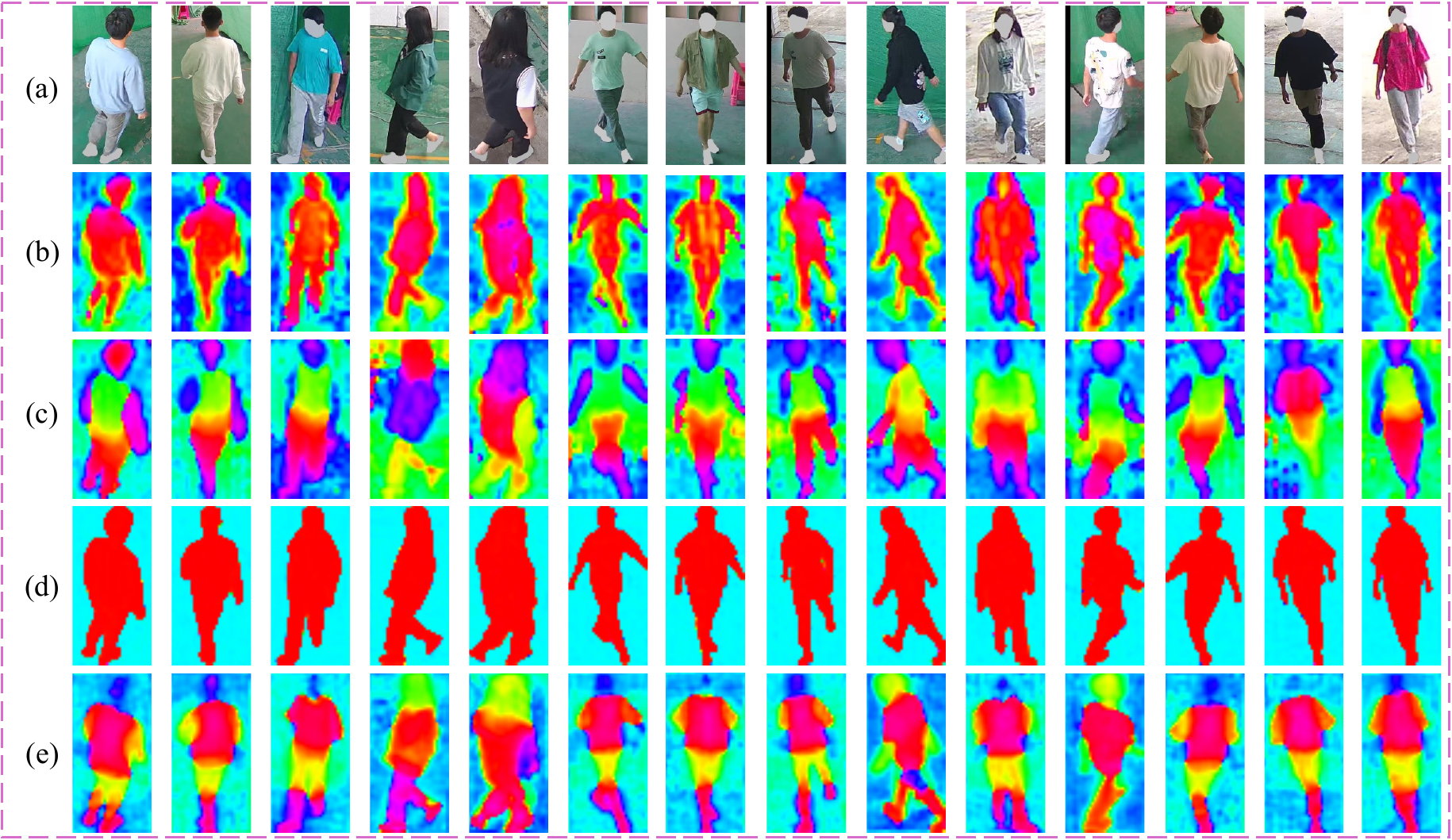}
    \caption{
    \textbf{Visualization of Injected Prior Features.}
    (a) Input RGB frames.
    (b) Shape-aware injected features $F'_{\mathrm{shp}}$ from
    $\mathrm{block}_1$ of the shape branch.
    (c) Semantic-aware injected features $F'_{\mathrm{sem}}$ from
    $\mathrm{block}_1$ of the semantic branch.
    (d) Compressed representations of $F'_{\mathrm{shp}}$ before
    final mask extraction in the Prior Head.
    (e) Compressed representations of $F'_{\mathrm{sem}}$ before
    final mask extraction in the Prior Head.
    }
    \label{fig:vis_prior_more}
\end{minipage}
\end{center}